%% file: main.tex
\documentclass[10pt,twocolumn,letterpaper]{article}

\usepackage[pagenumbers]{cvpr} 

\input{preamble}
\definecolor{cvprblue}{rgb}{0.21,0.49,0.74}
\usepackage[pagebackref,breaklinks,colorlinks,allcolors=cvprblue]{hyperref}

\def\confName{CVPR}
\def\confYear{2027}

\title{AlignVLA: Action and Progress Alignment for Robust Vision-Language-Action Models}

\author{
  JunLin Cui\textsuperscript{1}\quad
  Min Ren\textsuperscript{1,2}\quad
  Liuyu Xiang\textsuperscript{1}\quad
  Zhenbo Xu\textsuperscript{1}\quad
  Zhaofeng He\textsuperscript{1,2}\\
  \textsuperscript{1}Beijing University of Posts and Telecommunications\\
  \textsuperscript{2}Beijing Academy of Artificial Intelligence
}

\begin{document}

\makeatletter
\let\savedCVPRmaketitle\maketitle
\let\savedCVPRtitleblock\@maketitle

\newcommand{\makeSupplementTitle}[1]{%
  \begingroup
    \def\@title{#1}%
    \let\@author\@empty
    \let\@thanks\@empty
    \let\@maketitle\savedCVPRtitleblock
    \savedCVPRmaketitle
  \endgroup
}
\makeatother

\maketitle

\input{sec/0_abstract}    
\input{sec/1_intro}
\input{sec/2_related}
\input{sec/3_method.tex}
\input{sec/4_experiments.tex}
\input{sec/5_conclusion.tex}
\input{sec/6_llm.tex}
{
    \small
    \bibliographystyle{ieeenat_fullname}
    \bibliography{main}
}

\clearpage
\makeSupplementTitle{Supplementary Material}

\setcounter{section}{0}
\renewcommand{\thesection}{\arabic{section}}
\renewcommand{\theHsection}{supp.\arabic{section}}

\input{supplement/0_dataset}
\input{supplement/1_implementation}
\input{supplement/2_evaluation}


\end{document}

%% file: sec/0_abstract.tex
\begin{abstract}
Vision-Language-Action (VLA) models trained on large amounts of robotic demonstrations show considerable potential for generalizing manipulation skills to complex environment tasks. However, their performance often degrades sharply under perturbations, limiting reliable operation in changing conditions. This paper introduces AlignVLA, a perturbation alignment framework for robust robotic manipulation. Its core insight is that different perturbations affect expert demonstrations and their perturbed trajectories in different ways, requiring distinct alignment objectives. Uniform treatment of perturbations can hinder adaptation, while AlignVLA applies action and progress consistency selectively to preserve behavioral stability without suppressing necessary action changes. Combined with diffusion behavior cloning, these objectives encourage consistent behavior under irrelevant changes while allowing actions to adapt when control requirements change. Extensive experiments demonstrate strong performance and generalization across standard simulation benchmarks and real world scenarios. AlignVLA outperforms previous methods on both standard tasks and perturbed scenarios, demonstrating the effectiveness of exploiting perturbation relationships for robust VLA learning.
\end{abstract}

%% file: sec/1_intro.tex
\section{Introduction}
\label{sec:introduction}

Vision-Language-Action (VLA) models trained on diverse robotic demonstrations show potential for generalizing manipulation skills to complex environments~\cite{o2024open,kim2024openvla,black2024pi_0,liu2025rdt,hou2025dita,kim2025fine,qu2025spatialvla,intelligence2025pi_,hancock2026actions}. However, their performance degrades sharply under perturbations, limiting reliable operation beyond familiar conditions~\cite{dey2025revla,fei2026libero,xu2026affordance,wang2025exploring}. Recent work explores temporal modeling~\cite{zheng2025tracevla,li2026towards,lin2026hif,xiao2026ava,zhen20243d,zhang2026foreact,zhong2026acot}, visual adaptation~\cite{li2026vla,fu2026stablevla,hancock2025run,huang2026maps}, and robust optimization~\cite{guo2026robustness,zang2026test}, yet systematic evaluations reveal a gap between standard task performance and perturbation robustness~\cite{fei2026libero}. Learning robust policies from perturbed demonstrations therefore remains a significant challenge in robotic manipulation.

\begin{figure}[t]
\centering
\includegraphics[width=\columnwidth]{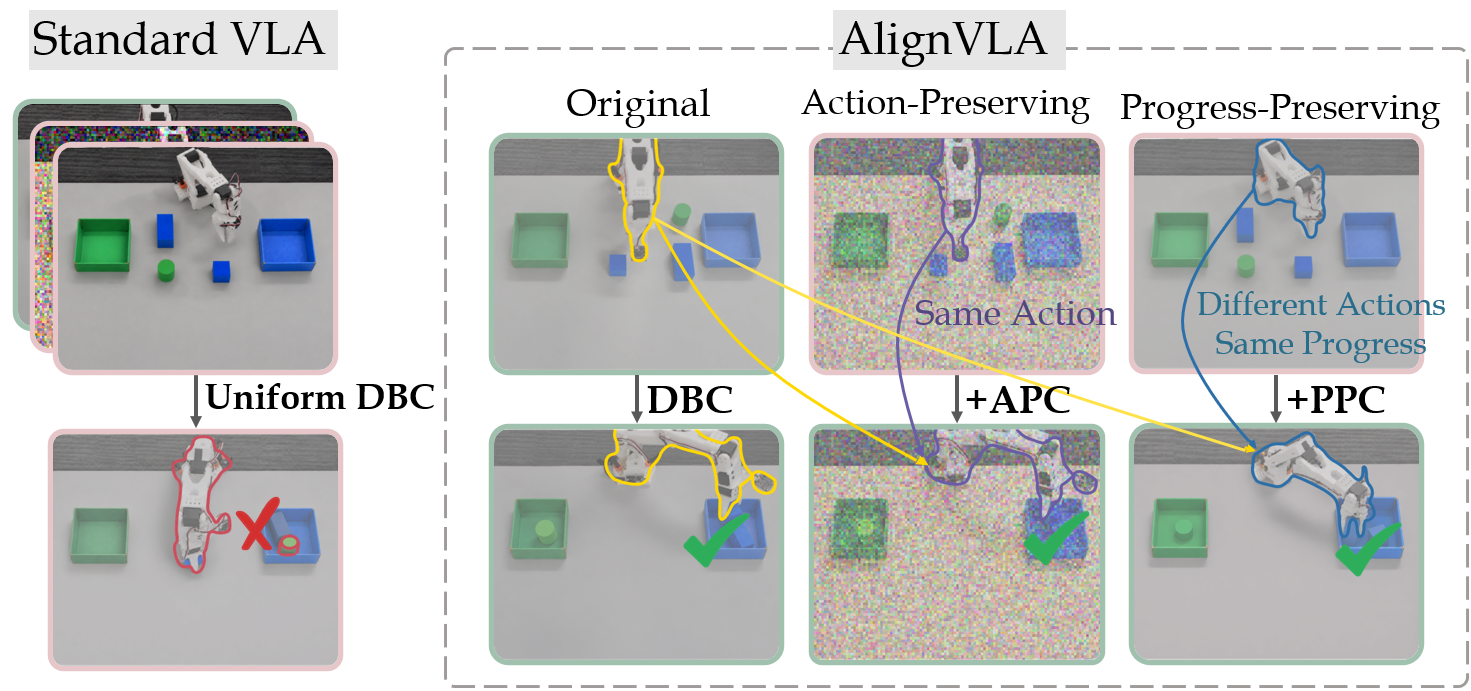}
\caption{AlignVLA extends Diffusion Behavior Cloning (DBC) with Action-Prediction-Consistency (APC) for action alignment and Progress-Prediction-Consistency (PPC) for stage alignment.}
\label{fig:trajectory_comparison}
\end{figure}

\begin{figure*}[t]
\centering
\includegraphics[width=\textwidth]{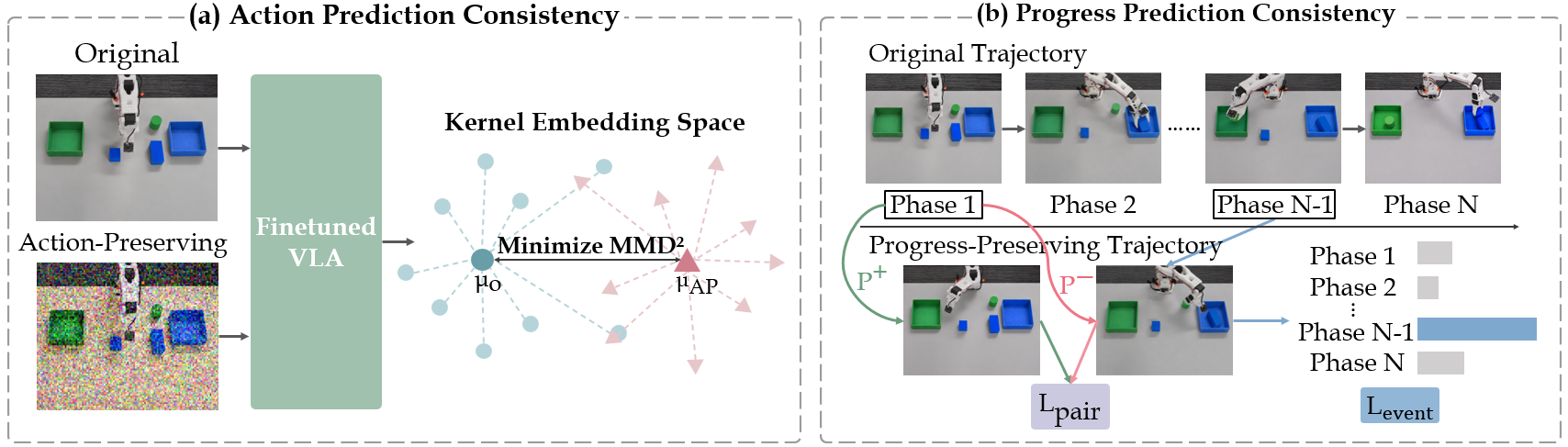}
\caption{Trajectory alignment in AlignVLA. (a) Action-Prediction-Consistency (APC) aligns conditional action distributions for original and action-preserving trajectories through squared maximum mean discrepancy. (b) Progress-Prediction-Consistency (PPC) combines stage contrastive learning and event classification to align stage semantics while allowing different actions and execution durations.}
\label{fig:apc_ppc}
\end{figure*}

Perturbations may preserve the required actions or require different actions to achieve the same task goal. Uniform Diffusion Behavior Cloning (DBC)~\cite{chi2025diffusion} supervises each demonstration independently, leaving control requirements or stage semantics implicit, potentially limiting robustness. As shown in Fig.~\ref{fig:trajectory_comparison}, we categorize trajectories according to the effects of perturbations on task execution. We distinguish action-preserving trajectories from progress-preserving trajectories accordingly. Action-preserving trajectories modify image appearance or paraphrase instructions while preserving the underlying physical state and the control requirements. Progress-preserving trajectories change the initial robot or object configurations, requiring different movements while retaining comparable stages toward the same task goal. Simply expanding the training set under a uniform DBC objective supervises individual inputs with demonstrated actions. It does not explicitly enforce action distribution consistency or stage correspondence across trajectories, leaving these relations to be learned implicitly rather than directly used for robustness.

To address this limitation, we propose AlignVLA, a perturbation alignment framework with specialized objectives for different trajectory types. As shown in Fig.~\ref{fig:apc_ppc}(a), Action-Prediction-Consistency (APC) aligns the action distributions predicted from original and action-preserving trajectories by minimizing their squared Maximum Mean Discrepancy (MMD)~\cite{gretton2012kernel}, encouraging consistent behaviour without matching individual samples. For progress-preserving trajectories, Progress-Prediction-Consistency (PPC) combines contrastive and classification learning, as shown in Fig.~\ref{fig:apc_ppc}(b): the stage contrastive objective aligns corresponding stages and separates different stages, while event classification provides explicit stage semantics. This promotes cross trajectory consistency and stage discriminability without requiring identical frame indices, durations, or actions. Both objectives are integrated with DBC, which supervises each trajectory using its own demonstrated actions.

This formulation enables AlignVLA to learn from paired demonstrations beyond individual action labels. Action-preserving trajectories support reliable predictions under input variation, while progress-preserving trajectories connect different executions through shared stage semantics. Together, these signals support generalization beyond the observations and execution paths in the demonstrations. Experiments demonstrate stronger performance under standard and perturbed conditions, with strong generalization to unseen scenarios and real robot manipulation.

Our main contributions are summarized as follows:
\begin{itemize}
\item We introduce two alignment objectives for different trajectory relationships: APC aligns conditional action distributions for action-preserving trajectories, while PPC combines stage contrastive learning and event classification for progress-preserving trajectories.
\item We propose AlignVLA, a VLA model jointly trained with perturbed demonstrations, DBC, and the proposed objectives to accommodate unchanged control requirements and necessary action adaptation.
\item We validate our method in simulation and real environments, demonstrating improved manipulation performance, perturbation robustness, and generalization.
\end{itemize}

%% file: sec/2_related.tex
\section{Related Work}
\label{sec:related_work}

\subsection{Vision-Language-Action Models}
VLA models adapt VLMs pretrained on extensive internet visual and language corpora to robotic control through learning from robot demonstrations, demonstrating promising generalization capabilities~\cite{o2024open,kim2024openvla,black2024pi_0,liu2025rdt,hou2025dita}. Recent research increasingly integrates semantic understanding with the spatial and temporal structure of manipulation, enabling policies to incorporate task context beyond direct mappings from observations to actions~\cite{zhao2025cot,lin2026hif,huang2026fast,zheng2025tracevla,li2026towards,xiao2026ava}. Another line of work extends policy learning beyond fixed observation settings and conventional robot demonstrations by incorporating active perception, mobile manipulation, and pretraining on human videos~\cite{li2025object,liu2026activevla,liu2026sapave,wu2025momanipvla,luo2026joint,feng2026spatial}. However, input changes can yield inconsistent action predictions despite unchanged control requirements~\cite{fei2026libero,guo2026robustness}, motivating AlignVLA to exploit relationships preserved between original and perturbed demonstrations.

\subsection{Robust Policy Learning}
Robust policy learning seeks to maintain reliable robotic control beyond the training conditions. Existing approaches improve the quality of information available to a policy or regulate its behavior during execution, reducing sensitivity to unfamiliar observations and unreliable predictions~\cite{dey2025revla,li2026vla,fu2026stablevla,liang2026adaptive,zang2026test,xu2026affordance}. Perturbation based training further encourages behavioral stability~\cite{guo2026robustness}, while broader evaluations reveal that robustness remains uneven across different changes~\cite{fei2026libero}. However, because prediction stability alone cannot ensure appropriate adaptation to environmental changes, AlignVLA distinguishes action distribution consistency from task stage consistency between original and perturbed demonstrations, explicitly modeling relationships left implicit by independent behavior cloning without suppressing necessary action adaptation.

%% file: sec/3_method.tex
\begin{figure*}[t]
\centering
\includegraphics[width=\textwidth]{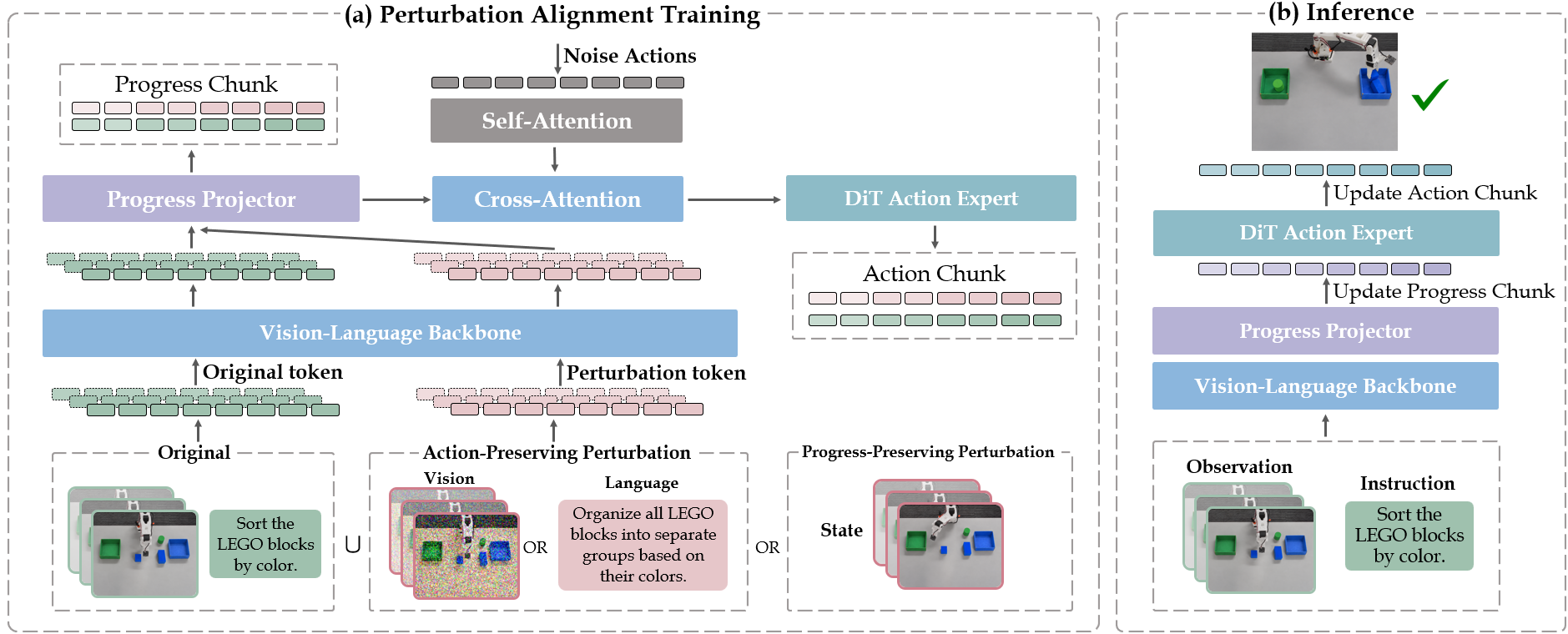}
\caption{Overview of AlignVLA. (a) Original and perturbed demonstrations pass through a shared visual and language backbone, whose features are mapped by the progress projector into conditioning tokens for the DiT action expert. Perturbation relationships guide supervision through APC on action distributions and PPC on stage representations, while DBC preserves the demonstrated action targets of each trajectory. (b) The trained policy predicts continuous action chunks from a single input stream.}
\label{fig:framework}
\end{figure*}

\section{Method}
\label{sec:method}

\begingroup
\newcommand{\AlignCell}[1]{%
  \makebox[\AlignCellWidth][c]{#1}%
}
\newcommand{\AlignBest}[1]{%
  \makebox[\AlignCellWidth][c]{%
    \colorbox[RGB]{205,227,255}{%
      \makebox[\AlignCellWidth][c]{\textbf{#1}}%
    }%
  }%
}

AlignVLA learns from perturbed demonstrations by formulating the relationships preserved across executions as explicit supervision. The formulation distinguishes unchanged control requirements from shared operation stages, allowing the policy to learn behavioral consistency while retaining the capacity to adapt actions to different physical conditions.

\subsection{AlignVLA Framework}
\label{sec:framework}

Given visual observations $\mathbf{o}_{t-L+1:t}$, a task instruction $\ell$, and the current robot state $\mathbf{s}_t$, we define the policy input as $\mathbf{x}_t=(\mathbf{o}_{t-L+1:t},\ell,\mathbf{s}_t)$. The prediction target is an action chunk $\mathbf{A}_t=(\mathbf{a}_t,\ldots,\mathbf{a}_{t+H-1})$, where $L$ denotes the observation history length, $H$ is the prediction horizon, and each action has $d_a$ dimensions. As shown in Fig.~\ref{fig:framework}(a), the backbone $E_{\theta_E}$ first extracts contextual features from the input. These features are subsequently mapped by the progress projector $G_{\theta_G}$ into conditioning tokens:
\begin{equation}
\mathbf{Z}_t
=
G_{\theta_G}\big(E_{\theta_E}(\mathbf{x}_t)\big).
\label{eq:policy_framework}
\end{equation}
The resulting representation $\mathbf{Z}_t$ corresponds to the progress chunk in the figure and provides the context for action generation according to $\widehat{\mathbf{A}}_t\sim\pi_{\theta_A}(\cdot\mid\mathbf{Z}_t)$. Specifically, the action expert processes noisy action tokens through self attention before incorporating the projected context through cross attention. Action features provide the queries, while progress tokens provide the keys and values. The conditioned features then determine the denoising update used to generate continuous actions. We denote all policy parameters by $\theta$.

\textbf{Trajectory relationships.} Action-preserving trajectories modify appearance or instruction wording without changing the physical state or control requirements. We collect their corresponding original and perturbed windows in $\mathcal{P}_{A}=\{(\mathbf{x}^{o},\mathbf{x}^{a})\}$, with superscripts $o$ and $a$ denoting the two input conditions. Progress-preserving trajectories instead involve physical changes that can alter the required actions and execution durations. Their candidate window relationships are represented by $\mathcal{P}_{P}=\{(\mathbf{x}^{o},\mathbf{x}^{p},y^{o},y^{p})\}$, where each original window is associated with windows from its corresponding state perturbed trajectories. Here, $p$ denotes the progress-preserving condition, and $y^{o}$ and $y^{p}$ specify the operation stages of the two windows. Matching stage labels establish positive relationships, whereas different labels establish negative relationships without requiring synchronized frame indices.

Both input conditions are processed separately by the same policy. The relationships in $\mathcal{P}_{A}$ determine action distribution supervision, while those in $\mathcal{P}_{P}$ determine stage supervision. DBC additionally preserves the demonstrated action targets associated with every trajectory.

\subsection{Action Prediction Consistency}
\label{sec:apc}

Although action-preserving trajectories retain control requirements, independent samples from a stochastic policy need not coincide. APC addresses this distinction by comparing conditional action distributions rather than individual sampled actions. As shown in Fig.~\ref{fig:apc_ppc}(a), the comparison is performed through squared maximum mean discrepancy in a reproducing kernel Hilbert space.

For each corresponding input pair $(\mathbf{x}^{o},\mathbf{x}^{a})\in\mathcal{P}_{A}$, the shared policy independently generates $M$ action chunks under each condition. After applying the same action normalization, we vectorize the chunks as $\mathbf{u}^{o}_{i}$ and $\mathbf{u}^{a}_{i}$. Let $\phi$ denote the feature map associated with a characteristic kernel $k$, satisfying $k(\mathbf{u},\mathbf{v})=\langle\phi(\mathbf{u}),\phi(\mathbf{v})\rangle_{\mathcal{H}}$. The empirical mean embedding under condition $r\in\{o,a\}$ is $\widehat{\boldsymbol{\mu}}^{r}=M^{-1}\sum_{i=1}^{M}\phi(\mathbf{u}^{r}_{i})$. We define:
\begin{equation}
\mathcal{L}_{\mathrm{APC}}
=
\mathbb{E}_{\mathcal{P}_{A}}
\left[
\left\|
\widehat{\boldsymbol{\mu}}^{o}
-
\widehat{\boldsymbol{\mu}}^{a}
\right\|_{\mathcal{H}}^{2}
\right],
\label{eq:apc_loss}
\end{equation}
where $\mathcal{H}$ is the associated Hilbert space and the expectation averages over corresponding input pairs. The kernel inner product identity allows the squared distance to be evaluated directly from similarities between action samples without explicitly constructing $\phi$. For a Gaussian kernel, the similarity is $k(\mathbf{u},\mathbf{v})=\exp(-\|\mathbf{u}-\mathbf{v}\|_2^2/(2\sigma^2))$, with bandwidth $\sigma$.

Computing the discrepancy separately for each corresponding input pair preserves the conditional nature of the objective and avoids aligning unrelated trajectory windows. Gradients pass through the generated actions into the shared policy, encouraging agreement between the two distributions while permitting variation among valid samples. APC thereby reduces systematic behavioral changes induced by appearance variations or equivalent instructions.

\subsection{Progress Prediction Consistency}
\label{sec:ppc}

Progress-preserving trajectories share operation stages but may require different actions because of changes in physical configurations. PPC therefore establishes consistency at the level of stage representations. As shown in Fig.~\ref{fig:apc_ppc}(b), stage contrastive learning relates original anchors to associated perturbed executions, while event classification provides explicit supervision for the stage represented by each window.

\textbf{Stage contrastive learning.} Each selected window $i$ from an original demonstration serves as an anchor with stage embedding $\mathbf{z}^{o}_i$. Its candidate set $\mathcal{C}(i)$ is constructed exclusively from windows in the associated state perturbed trajectories, whose embeddings are denoted by $\mathbf{z}^{p}_j$. The stage labels in $\mathcal{P}_{P}$ divide these candidates into a positive subset $\mathcal{P}^{+}(i)$ satisfying $y^{p}_j=y^{o}_i$ and a negative subset $\mathcal{P}^{-}(i)$ satisfying $y^{p}_j\neq y^{o}_i$. Thus, $\mathcal{C}(i)=\mathcal{P}^{+}(i)\cup\mathcal{P}^{-}(i)$, with original windows consistently serving as anchors and perturbed windows supplying both positive and negative examples.

We measure similarity using $s_{ij}=\operatorname{cos}(\mathbf{z}^{o}_i,\mathbf{z}^{p}_j)/\tau$, where $\tau>0$ controls the temperature. Normalization over the candidate set gives $\rho_{ij}=\exp(s_{ij})/\sum_{k\in\mathcal{C}(i)}\exp(s_{ik})$. For the set $\mathcal{I}_{o}$ of selected original anchors with at least one positive and one negative candidate, the stage contrastive objective is:
\begin{equation}
\mathcal{L}_{\mathrm{pair}}
=
-\frac{1}{|\mathcal{I}_{o}|}
\sum_{i\in\mathcal{I}_{o}}
\frac{1}{|\mathcal{P}^{+}(i)|}
\sum_{j\in\mathcal{P}^{+}(i)}
\log\rho_{ij}.
\label{eq:stage_contrastive}
\end{equation}
This objective encourages the original anchor to agree with perturbed windows from the same stage while remaining distinguishable from windows at different stages. Candidate selection is restricted to associated executions so that identical stage indices from unrelated tasks are not treated as equivalent. The resulting correspondence depends on operation semantics without imposing temporal proximity or identical physical configurations.

\textbf{Event classification.} The same stage embeddings are additionally used to predict explicit stage identities. A classifier maps $\mathbf{z}_i$ to stage probabilities $\mathbf{p}_i$ over the applicable stage vocabulary, which is specified by the task identity determined from the instruction. Let $\mathcal{B}_{P}$ denote the original anchors and perturbed candidate windows participating in PPC, with each window counted once. We supervise classification through:
\begin{equation}
\mathcal{L}_{\mathrm{event}}
=
-\frac{1}{|\mathcal{B}_{P}|}
\sum_{i\in\mathcal{B}_{P}}
\log p_{i,y_i},
\label{eq:event_classification}
\end{equation}
where $p_{i,y_i}$ denotes the predicted probability of the annotated stage. Combining the two terms gives $\mathcal{L}_{\mathrm{PPC}}=\mathcal{L}_{\mathrm{pair}}+\lambda_{\mathrm{event}}\mathcal{L}_{\mathrm{event}}$, with $\lambda_{\mathrm{event}}>0$ controlling the classification contribution.

Both terms supervise features derived from the progress chunk in Fig.~\ref{fig:framework}(a). Their combination provides relative stage relationships across executions together with explicit stage identities. Stage labels are used exclusively for training supervision, allowing the policy to learn stage consistency across trajectories with different frame indices, durations, physical configurations, and actions.

\subsection{Joint Optimization and Inference}
\label{sec:optimization}

\textbf{Diffusion behavior cloning.} DBC maintains the connection between each observed physical condition and the demonstrated actions of the corresponding trajectory. Given an action chunk $\mathbf{A}$, we sample diffusion step $n$ and Gaussian noise $\boldsymbol{\epsilon}$ to construct $\mathbf{A}^{(n)}=\sqrt{\bar{\alpha}_n}\mathbf{A}+\sqrt{1-\bar{\alpha}_n}\boldsymbol{\epsilon}$, where $\bar{\alpha}_n$ denotes the cumulative noise schedule. The complete conditioned noise predictor $\epsilon_{\theta}$ comprises the backbone, progress projector, and action expert. Its training objective is:
\begin{equation}
\mathcal{L}_{\mathrm{DBC}}
=
\frac{1}{Hd_a}
\mathbb{E}
\left[
\left\|
\boldsymbol{\epsilon}
-
\epsilon_{\theta}(\mathbf{A}^{(n)},n\mid\mathbf{x})
\right\|_{F}^{2}
\right],
\label{eq:dbc_loss}
\end{equation}
where the expectation is taken over demonstrations, diffusion steps, and noise. The Frobenius norm measures prediction error across the action chunk.

\begin{table*}[t]
\centering
\caption{Zero-shot task success rates (\%) on SimplerEnv. Results for Google Robot and WidowX Robot demonstrate the generalization capability of AlignVLA, with VM and VA denoting Visual Matching and Variant Aggregation.}
\label{tab:simpler}
\small
\setlength{\tabcolsep}{2.5pt}
\setlength{\fboxsep}{\tabcolsep}
\def\AlignCellWidth{3.6em}
\resizebox{\textwidth}{!}{%
\begin{tabular}{l*{15}{c}}
\toprule
& \multicolumn{10}{c}{Google Robot}
& \multicolumn{5}{c}{WidowX Robot} \\
\cmidrule(lr){2-11}
\cmidrule(lr){12-16}

Method
& \multicolumn{10}{@{}c@{}}{%
  \begin{tabular}[c]{*{10}{c}}
  \multicolumn{2}{c}{Pick Coke Can}
  & \multicolumn{2}{c}{Move Near}
  & \multicolumn{2}{c}{%
    \begin{tabular}[c]{@{}c@{}}
    Open/Close \\
    Drawer
    \end{tabular}%
  }
  & \multicolumn{2}{c}{Put in Drawer}
  & \multicolumn{2}{c}{Avg.} \\
  \cmidrule(lr){1-2}
  \cmidrule(lr){3-4}
  \cmidrule(lr){5-6}
  \cmidrule(lr){7-8}
  \cmidrule(lr){9-10}
  \AlignCell{VM}
  & \AlignCell{VA}
  & \AlignCell{VM}
  & \AlignCell{VA}
  & \AlignCell{VM}
  & \AlignCell{VA}
  & \AlignCell{VM}
  & \AlignCell{VA}
  & \AlignCell{VM}
  & \AlignCell{VA}
  \end{tabular}%
}
& \AlignCell{Carrot}
& \AlignCell{Eggplant}
& \AlignCell{Spoon}
& \AlignCell{%
  \begin{tabular}[c]{@{}c@{}}
  Stack \\
  Block
  \end{tabular}%
}
& \AlignCell{Avg.} \\

\midrule
OpenVLA~\cite{kim2024openvla}
& \AlignCell{25.7}
& \AlignCell{54.1}
& \AlignCell{55.0}
& \AlignCell{63.0}
& \AlignCell{59.7}
& \AlignCell{23.5}
& \AlignCell{0.0}
& \AlignCell{2.9}
& \AlignCell{35.1}
& \AlignCell{35.9}
& \AlignCell{4.2}
& \AlignCell{0.0}
& \AlignCell{8.3}
& \AlignCell{0.0}
& \AlignCell{3.1} \\

RT-2~\cite{brohan2023rt}
& \AlignCell{78.7}
& \AlignCell{82.3}
& \AlignCell{77.9}
& \AlignCell{79.2}
& \AlignCell{25.0}
& \AlignCell{35.5}
& \AlignCell{3.7}
& \AlignCell{20.6}
& \AlignCell{46.3}
& \AlignCell{54.4}
& \AlignCell{12.5}
& \AlignCell{0.0}
& \AlignCell{15.8}
& \AlignCell{0.0}
& \AlignCell{7.1} \\

$\pi_0$~\cite{black2024pi_0}
& \AlignCell{72.7}
& \AlignCell{75.2}
& \AlignCell{65.3}
& \AlignCell{63.7}
& \AlignCell{38.3}
& \AlignCell{25.6}
& \AlignCell{21.3}
& \AlignCell{10.1}
& \AlignCell{49.4}
& \AlignCell{43.7}
& \AlignCell{16.7}
& \AlignCell{29.2}
& \AlignCell{25.0}
& \AlignCell{12.5}
& \AlignCell{20.9} \\

TraceVLA~\cite{zheng2025tracevla}
& \AlignCell{45.0}
& \AlignCell{64.3}
& \AlignCell{63.8}
& \AlignCell{60.6}
& \AlignCell{63.1}
& \AlignBest{61.6}
& \AlignCell{11.1}
& \AlignCell{12.5}
& \AlignCell{45.8}
& \AlignCell{49.8}
& \AlignCell{16.6}
& \AlignCell{65.0}
& \AlignCell{4.2}
& \AlignCell{16.6}
& \AlignCell{27.7} \\

SpatialVLA~\cite{qu2025spatialvla}
& \AlignCell{79.3}
& \AlignCell{78.7}
& \AlignBest{90.0}
& \AlignBest{83.0}
& \AlignCell{54.6}
& \AlignCell{39.2}
& \AlignCell{0.0}
& \AlignCell{6.3}
& \AlignCell{56.0}
& \AlignCell{51.8}
& \AlignCell{25.0}
& \AlignBest{100.0}
& \AlignCell{16.7}
& \AlignCell{29.2}
& \AlignCell{42.7} \\

Ours
& \AlignBest{96.3}
& \AlignBest{89.6}
& \AlignCell{77.2}
& \AlignCell{70.5}
& \AlignBest{73.6}
& \AlignCell{60.1}
& \AlignBest{67.6}
& \AlignBest{65.1}
& \AlignBest{78.7}
& \AlignBest{71.3}
& \AlignBest{50.0}
& \AlignBest{100.0}
& \AlignBest{66.7}
& \AlignBest{33.3}
& \AlignBest{62.5} \\

\bottomrule
\end{tabular}%
}
\end{table*}

\begin{table*}[t]
\centering
\caption{Task success rates (\%) on LIBERO-Plus. AlignVLA improves robustness across all evaluated perturbation categories.}
\label{tab:libero_plus}
\small
\setlength{\tabcolsep}{3pt}
\setlength{\fboxsep}{\tabcolsep}
\def\AlignCellWidth{6em}
\resizebox{\textwidth}{!}{%
\begin{tabular}{lcccccccc}
\toprule
Method
& \AlignCell{Background}
& \AlignCell{Camera}
& \AlignCell{Lighting}
& \AlignCell{Noise}
& \AlignCell{Language}
& \AlignCell{Robot}
& \AlignCell{Layout}
& \AlignCell{Avg.} \\
\midrule
OpenVLA~\cite{kim2024openvla}
& \AlignCell{34.8}
& \AlignCell{0.8}
& \AlignCell{8.1}
& \AlignCell{15.2}
& \AlignCell{23.0}
& \AlignCell{3.5}
& \AlignCell{28.5}
& \AlignCell{16.3} \\
$\pi_0$~\cite{black2024pi_0}
& \AlignCell{81.4}
& \AlignCell{13.8}
& \AlignCell{85.0}
& \AlignCell{79.0}
& \AlignCell{58.8}
& \AlignCell{6.0}
& \AlignCell{68.9}
& \AlignCell{56.1} \\
Ours
& \AlignBest{89.3}
& \AlignBest{82.9}
& \AlignBest{92.8}
& \AlignBest{84.9}
& \AlignBest{90.6}
& \AlignBest{35.9}
& \AlignBest{74.8}
& \AlignBest{78.7} \\
\bottomrule
\end{tabular}%
}
\end{table*}

\begin{table}[t]
\centering
\caption{Task success rates (\%) on LIBERO. AlignVLA achieves superior performance across all reported suites.}
\label{tab:libero}
\small
\setlength{\tabcolsep}{3pt}
\setlength{\fboxsep}{\tabcolsep}
\def\AlignCellWidth{3.6em}
\resizebox{\columnwidth}{!}{%
\begin{tabular}{lccccc}
\toprule
Method
& \AlignCell{Spatial}
& \AlignCell{Object}
& \AlignCell{Goal}
& \AlignCell{Long}
& \AlignCell{Avg.} \\
\midrule
OpenVLA~\cite{kim2024openvla}
& \AlignCell{84.7}
& \AlignCell{88.4}
& \AlignCell{79.2}
& \AlignCell{53.7}
& \AlignCell{76.5} \\
$\pi_0$~\cite{black2024pi_0}
& \AlignCell{98.0}
& \AlignCell{97.8}
& \AlignCell{95.6}
& \AlignCell{85.8}
& \AlignCell{94.3} \\
Ours
& \AlignBest{98.2}
& \AlignBest{99.6}
& \AlignBest{96.9}
& \AlignBest{94.2}
& \AlignBest{97.2} \\
\bottomrule
\end{tabular}%
}
\end{table}

\textbf{Joint objective.} We train the shared policy by minimizing the weighted sum:
\begin{equation}
\begin{aligned}
\mathcal{L}_{\mathrm{total}}
={}&
\mathcal{L}_{\mathrm{DBC}}
+\lambda_{\mathrm{APC}}\mathcal{L}_{\mathrm{APC}}
+\lambda_{\mathrm{PPC}}\mathcal{L}_{\mathrm{PPC}},
\end{aligned}
\label{eq:total_loss}
\end{equation}
where $\lambda_{\mathrm{APC}}$ and $\lambda_{\mathrm{PPC}}$ balance the consistency objectives. DBC is evaluated on all demonstrations, while APC and PPC use the eligible windows specified by $\mathcal{P}_{A}$ and $\mathcal{P}_{P}$, respectively. Each loss is averaged over its applicable samples. Through the action generation path, DBC and APC update the trainable parameters of the backbone, progress projector, and action expert. PPC updates the backbone and progress projector through stage supervision, with the classification term additionally optimizing the stage classifier.

\textbf{Inference.} As shown in Fig.~\ref{fig:framework}(b), the trained policy processes a single input stream through the backbone and progress projector to obtain the context for iterative action denoising. The robot executes a selected prefix of the resulting action chunk before acquiring updated observations for the next prediction. Auxiliary branches used for stage contrastive learning and classification are removed, while the progress projector and its output tokens remain in the action generation path. Inference therefore requires neither paired demonstrations nor stage labels.

%% file: sec/4_experiments.tex
\section{Experiments}
\label{sec:experiments}

We benchmark AlignVLA against widely used VLA models to evaluate manipulation performance, robustness, and generalization. After assessing standard performance on LIBERO~\cite{liu2023libero} and perturbation robustness on LIBERO-Plus~\cite{fei2026libero} in Sec.~\ref{sec:exp_libero}, we examine zero-shot performance on SimplerEnv~\cite{li2024evaluating} and real world manipulation on SO101 in Sec.~\ref{sec:exp_real_data}. Qualitative comparisons in Sec.~\ref{sec:exp_attention} reveal differences in attention and execution under perturbations. We examine the contributions of perturbed demonstrations and training objectives, as well as sensitivity to correspondence mismatches, through controlled ablations in Sec.~\ref{sec:exp_ablation}.

\textbf{Training setup.} We initialize AlignVLA from a 7B VLA backbone combining SigLIP~\cite{zhai2023sigmoid} and DINOv2~\cite{oquab2023dinov2} vision encoders with LLaMA2-7B~\cite{touvron2023llama}. Our pretraining data mixture consists of datasets released by Bridge-v2~\cite{walke2023bridgedata}, Fractal~\cite{brohan2022rt}, Project-IRA~\cite{project_ira_2026}, and SmolVLA~\cite{shukor2025smolvla}. We then fine-tune on our constructed LIBERO~\cite{liu2023libero} and real world demonstrations. We train on four-frame observation histories at $224\times224$ resolution, predicting 8-step, 7D action chunks with a 12-layer DiT-B action expert containing 135M parameters. The model is fine-tuned for 5k steps using the AdamW optimizer~\cite{loshchilov2017decoupled} with a learning rate of $2\times10^{-5}$ and a batch size of 32 across four RTX 3090 GPUs, taking approximately five days to complete.

\begin{figure*}[t]
\centering
\includegraphics[width=\textwidth]{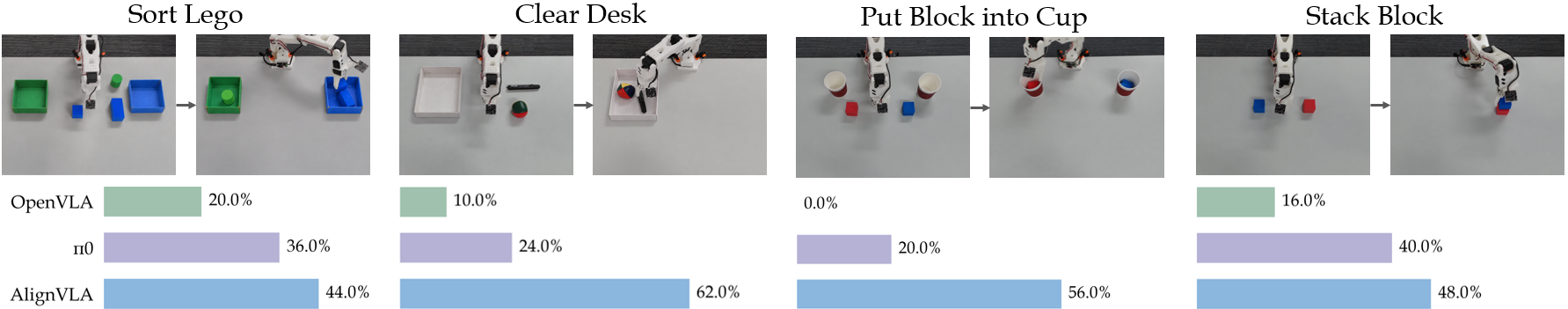}
\caption{Real world evaluation. We select three long horizon tasks and one short horizon task to demonstrate the effectiveness of learning from action and progress relationships between demonstrations.}
\label{fig:so101}
\end{figure*}

\begin{figure}[t]
\centering
\includegraphics[width=\columnwidth]{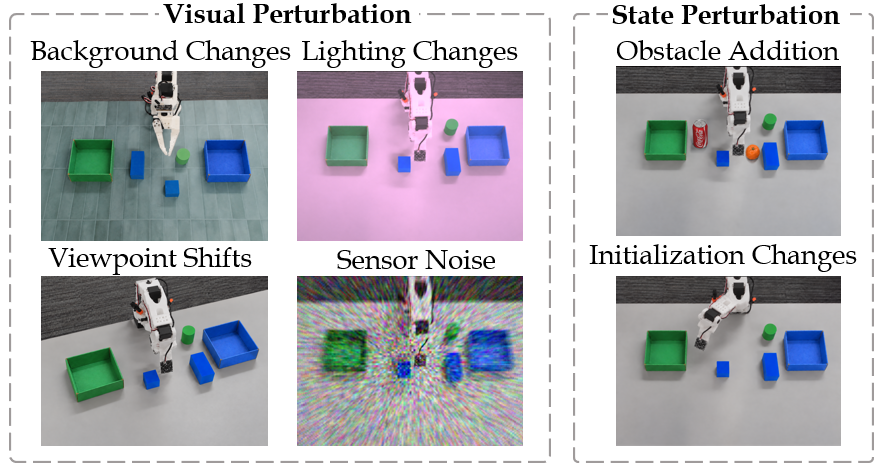}
\caption{Visual and state perturbations for real world evaluation. We change background, lighting, viewpoint, and sensor noise, and introduce obstacles and initialization changes to examine robustness under different perturbations.}
\label{fig:real_perturbations}
\end{figure}

\subsection{Simulation Benchmarks}
\label{sec:exp_libero}

\textbf{LIBERO.} We evaluate on LIBERO to examine whether learning from perturbed demonstrations also benefits performance under familiar conditions. As shown in Tab.~\ref{tab:libero}, AlignVLA outperforms both OpenVLA and $\pi_0$ across all reported suites. The improvement is particularly substantial on long horizon tasks, where errors can accumulate across successive operations. These results show that the proposed training formulation improves performance on standard tasks in addition to strengthening robustness to perturbations.

\textbf{LIBERO-Plus.} We evaluate the same LIBERO policy in LIBERO-Plus~\cite{fei2026libero} to assess generalization without further fine-tuning. As shown in Tab.~\ref{tab:libero_plus}, the performance gap widens under perturbations, as OpenVLA~\cite{kim2024openvla} and $\pi_0$~\cite{black2024pi_0} exhibit weaknesses across perturbation categories while AlignVLA consistently achieves higher success rates. AlignVLA shows gains under camera and language variations, suggesting reduced reliance on familiar views and instruction wording. Performance under robot state changes also improves, though this remains the hardest category for AlignVLA, highlighting the difficulty of adapting control to changed physical conditions.

\subsection{Real World Manipulation}
\label{sec:exp_real_data}

\textbf{Zero-shot on SimplerEnv.} We evaluate policies trained with real world demonstrations on SimplerEnv~\cite{li2024evaluating} without additional fine-tuning in the evaluation environments. As shown in Tab.~\ref{tab:simpler}, AlignVLA achieves the highest reported average performance for both robot platforms. Baseline performance varies substantially across tasks, with TraceVLA and SpatialVLA showing advantages on specific tasks. AlignVLA improves aggregate performance across these settings, although it does not lead on every individual task. These results demonstrate generalization across evaluation conditions while indicating that task specific limitations remain.

\begin{table}[t]
\centering
\caption{Task success rates (\%) under real world perturbations. AlignVLA achieves superior performance across visual, language, and state perturbations.}
\label{tab:real_robustness}
\small
\setlength{\tabcolsep}{3pt}
\setlength{\fboxsep}{\tabcolsep}
\def\AlignCellWidth{4.5em}
\resizebox{\columnwidth}{!}{%
\begin{tabular}{lcccc}
\toprule
Method
& \AlignCell{Visual}
& \AlignCell{Language}
& \AlignCell{State}
& \AlignCell{Avg.} \\
\midrule
OpenVLA~\cite{kim2024openvla}
& \AlignCell{6.3}
& \AlignCell{8.8}
& \AlignCell{3.8}
& \AlignCell{6.3} \\
$\pi_0$~\cite{black2024pi_0}
& \AlignCell{25.0}
& \AlignCell{27.5}
& \AlignCell{16.3}
& \AlignCell{22.9} \\
Ours
& \AlignBest{40.0}
& \AlignBest{48.8}
& \AlignBest{32.5}
& \AlignBest{40.4} \\
\bottomrule
\end{tabular}%
}
\end{table}

\begin{figure*}[t]
\centering
\includegraphics[width=\textwidth]{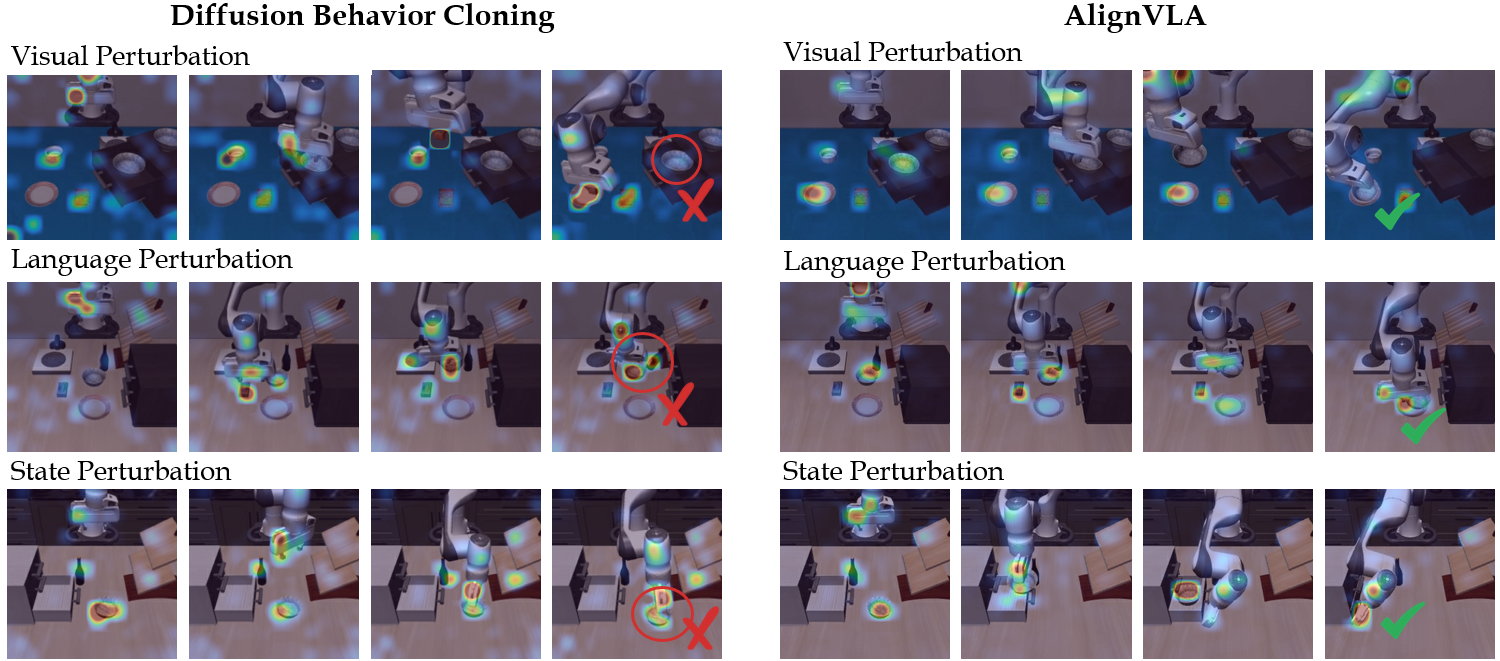}
\caption{Attention under perturbations on LIBERO-Plus. We compare DBC with the full optimization objective using the same architecture and identical training demonstrations. The complete objective maintains attention on task relevant regions, whereas DBC produces scattered attention over irrelevant backgrounds and execution errors even under minor perturbations.}
\label{fig:attention}
\end{figure*}

\textbf{Real world manipulation.} We select three long horizon tasks and one short horizon task to evaluate AlignVLA in real world manipulation. As shown in Fig.~\ref{fig:so101}, AlignVLA outperforms OpenVLA~\cite{kim2024openvla} and $\pi_0$~\cite{black2024pi_0} across the four tasks, with substantial gains in clear desk and put block into cup. These tasks involve multiple object interactions and require actions grounded in the current task stage and physical state. AlignVLA learns from demonstrations with different motion paths by associating distinct executions through shared stage semantics. The results support the effectiveness of learning action and progress relationships between demonstrations for real world manipulation.

\textbf{Real world robustness.} We evaluate AlignVLA under different perturbations, with visual and state perturbations shown in Fig.~\ref{fig:real_perturbations} and language instruction paraphrases provided in the appendix. As shown in Tab.~\ref{tab:real_robustness}, AlignVLA outperforms OpenVLA~\cite{kim2024openvla} and $\pi_0$~\cite{black2024pi_0} across the three categories with an average success rate of 40.4\%. The largest improvement over $\pi_0$ occurs under language perturbations, reaching 21.3\%. Under state perturbations that alter available motion paths, AlignVLA achieves nearly twice the success rate of $\pi_0$~\cite{black2024pi_0}. These results show that AlignVLA maintains its advantage on standard real world tasks even under perturbations.

\subsection{Qualitative Analysis}
\label{sec:exp_attention}

We examine the effect of training objectives using the same AlignVLA architecture and identical demonstrations, comparing standard DBC~\cite{chi2025diffusion} with our proposed training formulation. As shown in Fig.~\ref{fig:attention}, the policy trained with DBC exhibits scattered attention over task irrelevant regions under perturbations. With our objectives, attention remains concentrated on manipulated objects and relevant interaction regions throughout execution. Without explicit alignment, substantial attention falls on background objects rather than the manipulation target, making the visual focus less selective for the ongoing task. In the language perturbation example, this setting also produces contact with a task irrelevant wine bottle, revealing an unsafe interaction alongside task failure. Incorporating our objectives reduces attention to irrelevant scene content and supports accurate interactions with target objects as the manipulation proceeds.

State perturbations further reveal differences in the response to changed physical configurations. The DBC baseline fails to adjust its actions, whereas the same architecture trained with our objectives maintains focus on the current interaction regions and modifies its movements to complete the task. The distinction is thus reflected in both the spatial distribution of attention and the resulting manipulation behavior. These observations highlight the value of exploiting trajectory relationships to learn task relevant representations. Action distribution alignment reduces sensitivity to irrelevant input changes, while stage alignment supports task understanding across different physical executions.

\subsection{Ablation Studies}
\label{sec:exp_ablation}

We conduct controlled ablations to separate the effects of additional demonstrations, alignment objectives, and correspondence quality. Model architecture and evaluation settings are kept fixed within each comparison.

\textbf{Perturbed demonstrations and consistency objectives.} Tab.~\ref{tab:main_ablation} evaluates the contributions of additional perturbed demonstrations, APC, and PPC while maintaining the same model architecture. Training with DBC on the expanded demonstration collection improves performance compared with training on the original demonstrations, although performance remains below that of configurations with explicit alignment. This difference demonstrates that incorporating additional perturbed demonstrations alone is insufficient to attain the performance improvements achieved through explicit alignment. Incorporating either APC or PPC produces further improvements across the three evaluations, demonstrating the value of using trajectory relationships beyond independent action supervision. When the two objectives are applied individually, APC delivers greater performance improvements, whereas their joint application achieves the best performance across standard tasks, perturbed scenarios, and real world manipulation. The additional improvement achieved by combining the objectives over applying either one individually supports the use of distinct constraints for action distribution consistency and stage consistency.

\begin{table}[t]
\centering
\caption{Ablations of perturbed demonstrations and consistency objectives. We examine the contributions of training with additional perturbed demonstrations, APC, and PPC. Explicit alignment improves performance beyond adding perturbed demonstrations alone.}
\label{tab:main_ablation}
\scriptsize
\setlength{\tabcolsep}{2.5pt}
\setlength{\fboxsep}{\tabcolsep}
\def\AlignCellWidth{6em}
\resizebox{\columnwidth}{!}{%
\begin{tabular}{lcccccc}
\toprule
Setting & Augmentation & APC & PPC
& \AlignCell{LIBERO}
& \AlignCell{LIBERO-Plus}
& \AlignCell{Real World} \\
\midrule
Original + DBC
& $\times$ & $\times$ & $\times$
& \AlignCell{78.2}
& \AlignCell{25.0}
& \AlignCell{22.5} \\
Augmented + DBC
& $\checkmark$ & $\times$ & $\times$
& \AlignCell{84.6}
& \AlignCell{39.0}
& \AlignCell{32.0} \\
+ APC
& $\checkmark$ & $\checkmark$ & $\times$
& \AlignCell{94.8}
& \AlignCell{68.9}
& \AlignCell{47.5} \\
+ PPC
& $\checkmark$ & $\times$ & $\checkmark$
& \AlignCell{92.4}
& \AlignCell{61.4}
& \AlignCell{44.0} \\
Ours
& $\checkmark$ & $\checkmark$ & $\checkmark$
& \AlignBest{97.2}
& \AlignBest{78.7}
& \AlignBest{52.5} \\
\bottomrule
\end{tabular}%
}
\end{table}

\begin{table}[t]
\centering
\caption{Ablations of PPC components. We examine stage contrastive learning and event classification with APC disabled. Combining both objectives improves performance across all three evaluations.}
\label{tab:ppc_ablation}
\scriptsize
\setlength{\tabcolsep}{3pt}
\setlength{\fboxsep}{\tabcolsep}
\def\AlignCellWidth{6em}
\resizebox{\columnwidth}{!}{%
\begin{tabular}{lccccc}
\toprule
Setting
& $\mathcal{L}_{\mathrm{pair}}$
& $\mathcal{L}_{\mathrm{event}}$
& \AlignCell{LIBERO}
& \AlignCell{LIBERO-Plus}
& \AlignCell{Real World} \\
\midrule
w/o PPC
& $\times$ & $\times$
& \AlignCell{84.6}
& \AlignCell{39.0}
& \AlignCell{32.0} \\
$+\mathcal{L}_{\mathrm{pair}}$
& $\checkmark$ & $\times$
& \AlignCell{89.0}
& \AlignCell{53.9}
& \AlignCell{41.0} \\
$+\mathcal{L}_{\mathrm{event}}$
& $\times$ & $\checkmark$
& \AlignCell{88.6}
& \AlignCell{57.1}
& \AlignCell{39.5} \\
w/ PPC
& $\checkmark$ & $\checkmark$
& \AlignBest{92.4}
& \AlignBest{61.4}
& \AlignBest{44.0} \\
\bottomrule
\end{tabular}%
}
\end{table}

\textbf{PPC Objectives.} We conduct ablation studies on stage contrastive learning and event classification while keeping APC disabled to assess their individual contributions to PPC. We retain the same model architecture and training demonstrations throughout, allowing the effects of these two objectives to be evaluated under consistent experimental conditions. As shown in Tab.~\ref{tab:ppc_ablation}, incorporating either component leads to an improvement in performance compared with the configuration that does not include PPC. The relative benefits of the two objectives differ across evaluation settings: event classification yields a greater improvement on LIBERO-Plus, whereas stage contrastive learning achieves better performance on LIBERO and real world tasks. Using both objectives together provides further improvements over using either objective individually across all three evaluations. These findings support learning stage representations by drawing on both correspondence across trajectories and explicit stage labels, rather than depending exclusively on either source of supervision.

\textbf{Sensitivity to mismatch rate.} We examine APC and PPC separately to assess their sensitivity to incorrect alignment supervision. For APC, the mismatch rate denotes the proportion of eligible action-preserving correspondences replaced with incorrect window matches. This changes the conditions selected for action distribution alignment without modifying the demonstrations themselves. For PPC, original demonstration stage labels remain correct, while a specified proportion of valid state perturbed windows receive incorrect stage labels. Both stage contrastive learning and event classification use the same modified labels, so the errors affect sample selection and stage prediction supervision together. Demonstrated action targets remain unchanged in both experiments, preserving the supervision used by DBC.

\begin{figure}[t]
\centering
\includegraphics[width=\columnwidth]{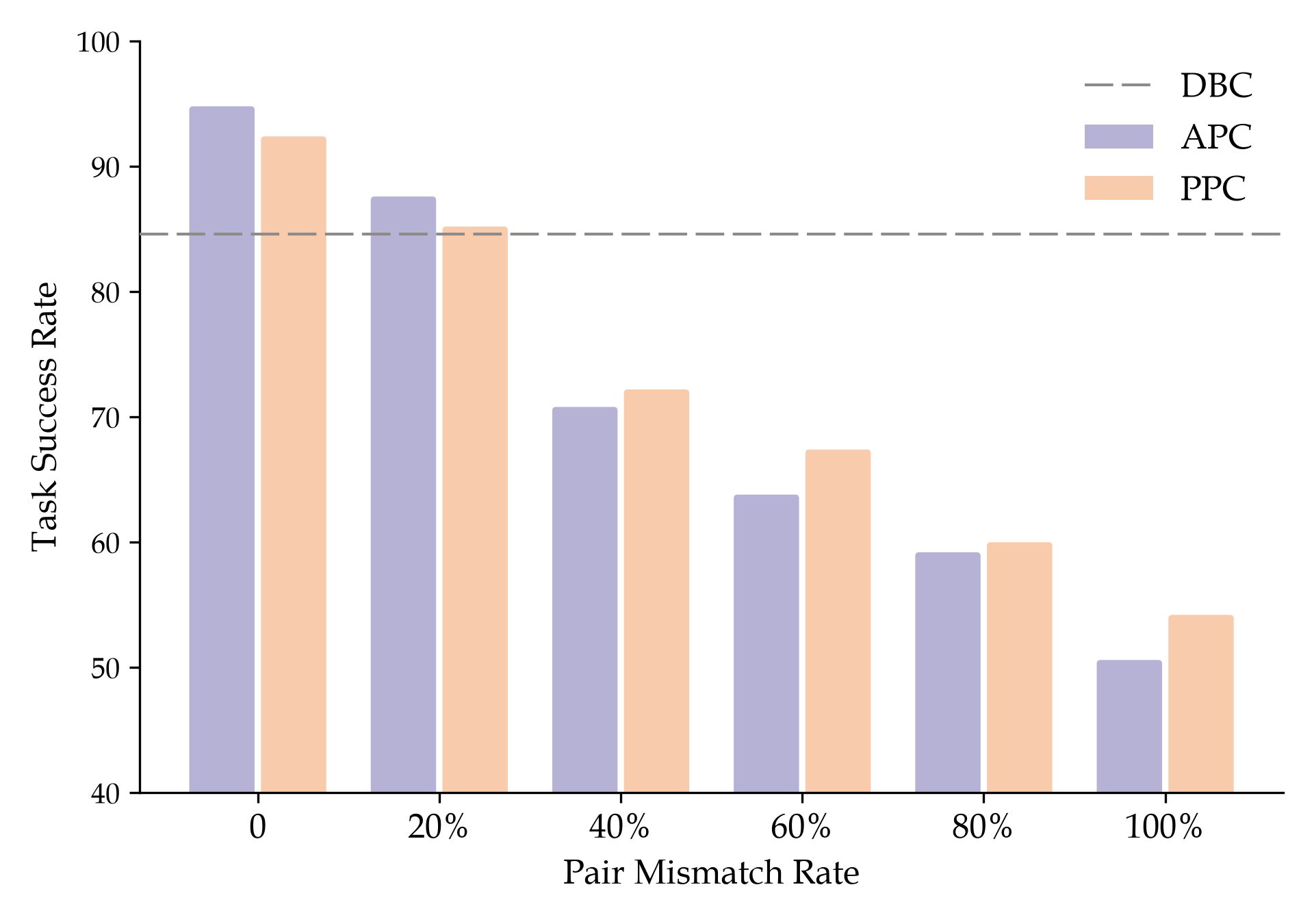}
\caption{Sensitivity of APC and PPC to different mismatch rates on LIBERO. Performance decreases as the mismatch rate increases, falling below the DBC baseline when the mismatch rate reaches 40\%.}
\label{fig:mismatch}
\end{figure}

As shown in Fig.~\ref{fig:mismatch}, both objectives remain above the DBC baseline at a 20\% mismatch rate, indicating that some incorrect supervision can be tolerated without eliminating the benefits of alignment. Performance falls below the baseline when the mismatch rate reaches 40\% and continues to decline as errors increase. Incorrect APC matches encourage agreement between conditions that may require different actions. Incorrect PPC labels can assign corresponding stages as negatives and different stages as positives while also providing incorrect classification targets. These errors introduce constraints that conflict with valid trajectory relationships and can interfere with learning from demonstrated actions. The decline below DBC shows that alignment quality determines whether relational supervision benefits policy learning, with sufficiently inaccurate matches becoming more harmful than omitting the alignment objective.

\endgroup

%% file: sec/5_conclusion.tex
\section{Conclusion}
\label{sec:conclusion}

We presented AlignVLA, a unified perturbation alignment framework that exploits relationships between original and perturbed demonstrations for robust robotic manipulation. By treating action-preserving and progress-preserving trajectories differently, AlignVLA aligns action distributions when control requirements remain unchanged and stage representations when physical changes require different actions. Integrating these objectives with diffusion behavior cloning improves the utilization of perturbed demonstrations beyond independent action supervision. Experiments on standard simulation benchmarks, unseen scenarios, and real world tasks demonstrate improved performance, robustness, and generalization. Ablations further validate the contributions of both alignment objectives and highlight the importance of accurate trajectory correspondence.

%% file: sec/6_llm.tex


\section*{Acknowledgments}

\begingroup
\setlength{\parfillskip}{0pt plus 1fil}
This work is supported by Beijing Academy of Artificial Intelligence (BAAI). This work is supported in part by the Beijing Major Science and Technology Project under Contract No. Z251100008125041.
\par
\endgroup

%% file: supplement/0_dataset.tex
\setcounter{secnumdepth}{4}

\section{Demonstration Construction}
\label{sec:supp_dataset}

\subsection{Action-Preserving Trajectories.}
\label{sec:perturbation_construction}

We construct action-preserving trajectories from 50 original demonstrations per task. For LIBERO, these are the 50 demonstrations provided by the official dataset, while each real world task uses 50 demonstrations collected through manual teleoperation. The perturbations include four types of visual changes and instruction paraphrasing. Visual perturbations modify image observations while preserving the instruction, whereas language perturbations rewrite the instruction without changing the observations. Both preserve the physical state and demonstrated actions. Each perturbed trajectory remains associated with its original demonstration.

\subsubsection{Visual Perturbations.}
\label{sec:visual_perturbations}
Visual perturbations are introduced through background changes, viewpoint shifts, lighting changes, and sensor noise. The following sections describe the construction settings for each type.

\paragraph{Background Changes.}
We replace the tabletop background to vary scene appearance. For each task in LIBERO and the real world, we construct 
\begin{equation}
N_{\mathrm{background}}=20
\end{equation}
background variants. The background sets are not identical across tasks, providing task dependent variations in visual appearance.

\paragraph{Viewpoint Shifts.}
We vary camera orientation and focal length through horizontal rotation $h$, vertical rotation $v$, and focal scaling $s$. Horizontal rotation jointly rotates the camera position and orientation about the $z$ axis, while vertical rotation applies the corresponding rotation about the $y$ axis. Focal scaling multiplies the camera focal length by $s$. The horizontal angles are $h\in\{-25^\circ,0^\circ,25^\circ\}$, the vertical angles are $v\in\{5^\circ,10^\circ,15^\circ\}$, and the focal scaling factors are $s\in\{1.25,1.5,2.0\}$.

We combine these parameters through their Cartesian product, giving
\begin{equation}
N_{\mathrm{viewpoint}}
=
|\mathcal{H}|\,|\mathcal{V}|\,|\mathcal{S}|
=
3\times3\times3
=
27,
\label{eq:viewpoint_configurations}
\end{equation}
where $\mathcal{H}$, $\mathcal{V}$, and $\mathcal{S}$ denote the horizontal angle, vertical angle, and focal scaling sets, respectively. We verified that the robot and task objects remain within the camera view for these configurations across all LIBERO and real world tasks. The viewpoint changes therefore preserve their visibility without modifying the underlying physical execution or its action targets.

\begin{figure}[t]
\centering
\includegraphics[width=\columnwidth]{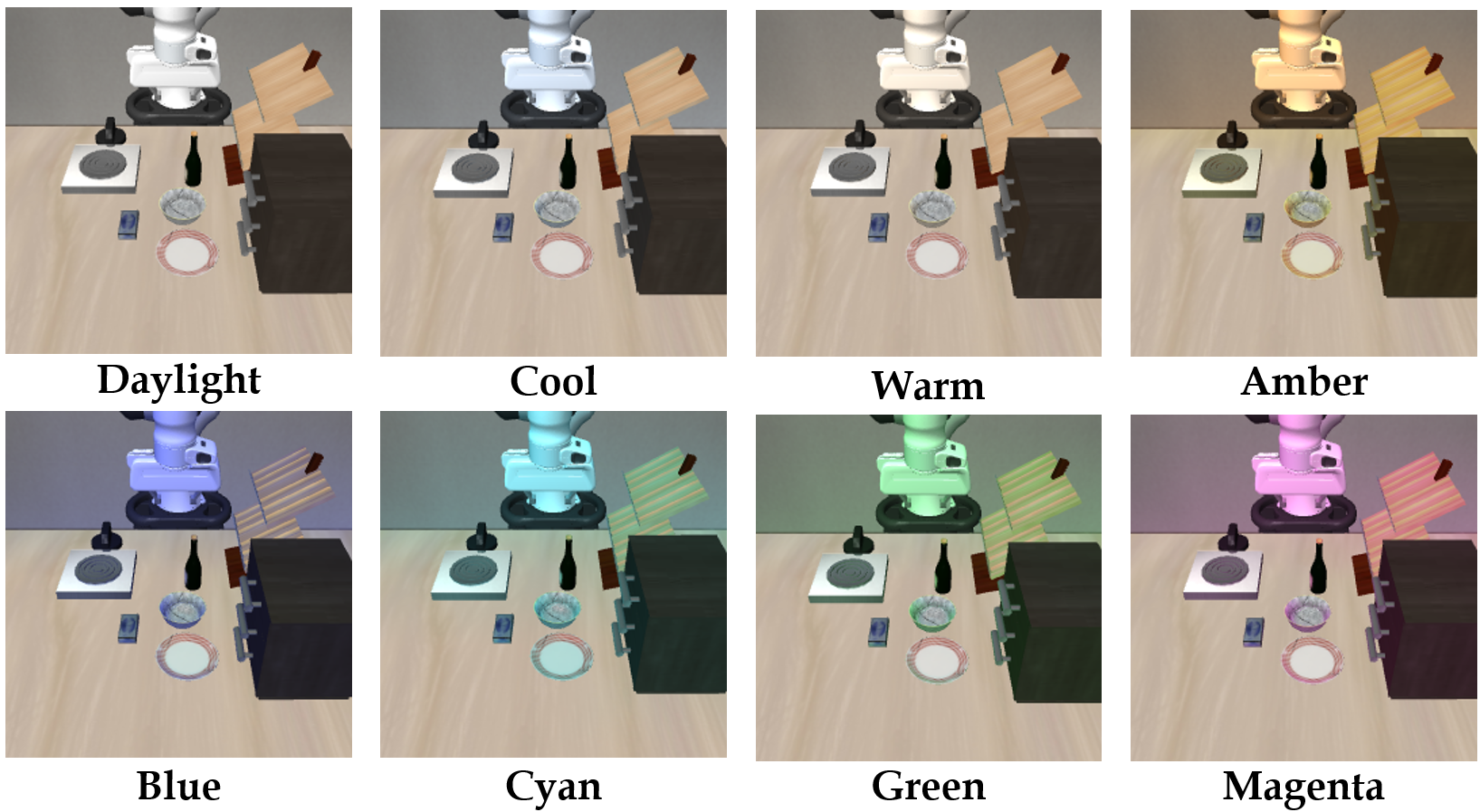}
\caption{Lighting perturbations for action-preserving trajectories, covering eight lighting conditions.}
\label{fig:supp_lighting}
\end{figure}

\begin{figure}[t]
\centering
\includegraphics[width=\columnwidth]{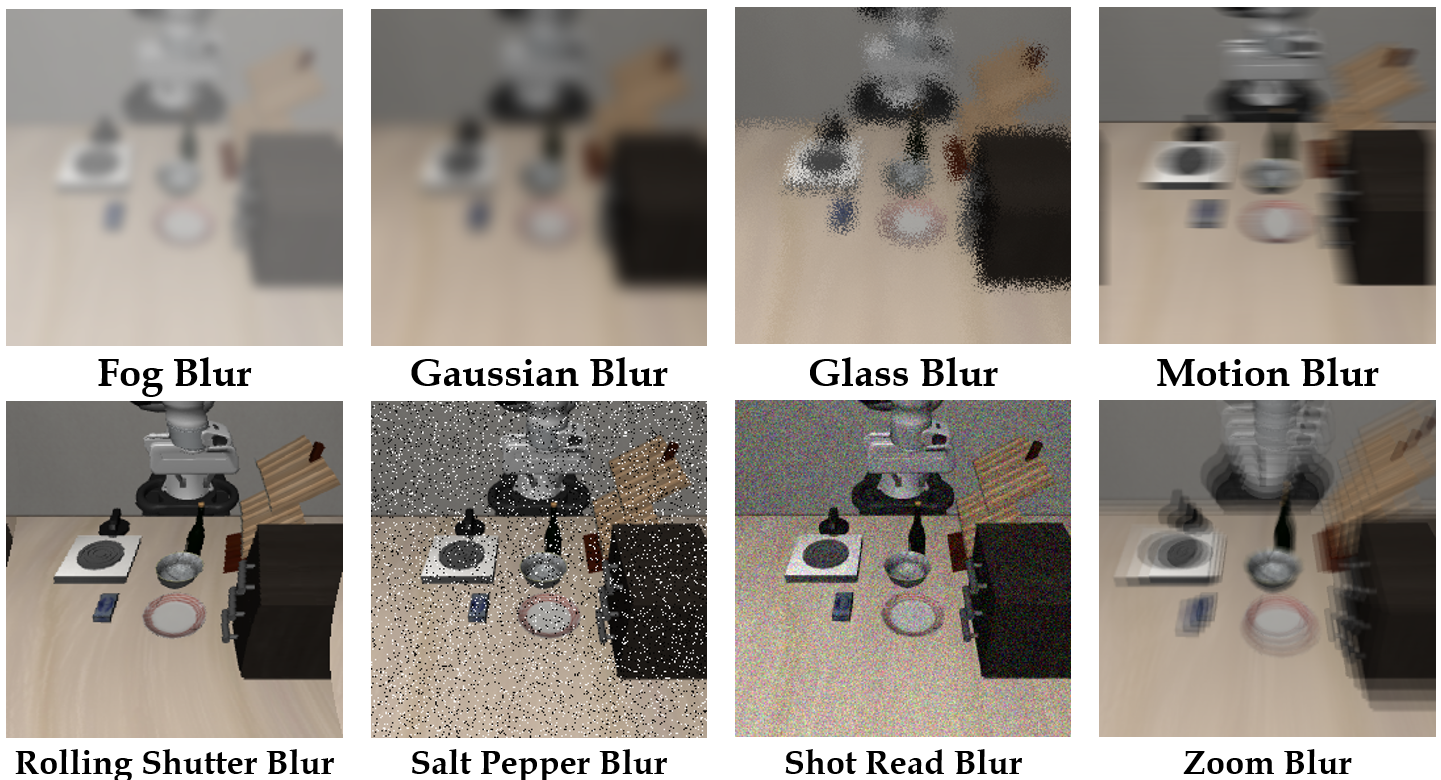}
\caption{Sensor noise perturbations for action-preserving trajectories, covering eight image degradation types.}
\label{fig:supp_noise}
\end{figure}

\begin{table*}[t]
\centering
\caption{Examples of language perturbations for the instruction ``Sort the LEGO blocks by color''. Each category changes the instruction wording while retaining the color sorting objective.}
\label{tab:supp_language}
\small
\setlength{\tabcolsep}{6pt}
\renewcommand{\arraystretch}{1.15}
\begin{tabular}{@{}ll@{}}
\toprule
\parbox[c]{0.20\textwidth}{Category}
& \parbox[c]{0.76\textwidth}{Instruction} \\
\midrule
\parbox[c]{0.20\textwidth}{Original}
& \parbox[c]{0.76\textwidth}{Sort the LEGO blocks by color.} \\
\midrule
\parbox[c]{0.20\textwidth}{Goal First}
& \parbox[c]{0.76\textwidth}{Finish with the scattered blocks reorganized into clearly separated sets of matching colors.} \\
\parbox[c]{0.20\textwidth}{Irrelevant Additions}
& \parbox[c]{0.76\textwidth}{Before beginning anything else, separate the loose blocks according to their colors.} \\
\parbox[c]{0.20\textwidth}{Spatial Rewriting}
& \parbox[c]{0.76\textwidth}{Move matching-colored blocks closer together while keeping different colors separated.} \\
\parbox[c]{0.20\textwidth}{Step Breakdown}
& \parbox[c]{0.76\textwidth}{Inspect a LEGO block, identify its color, move it to the matching group, and repeat.} \\
\parbox[c]{0.20\textwidth}{Commonsense Addition}
& \parbox[c]{0.76\textwidth}{Place matching blocks together while leaving space between different color groups.} \\
\bottomrule
\end{tabular}
\end{table*}

\paragraph{Lighting Changes.}
As shown in Fig.~\ref{fig:supp_lighting}, we modify image illumination using eight lighting conditions. Each condition is applied at three intensity levels, producing
\begin{equation}
N_{\mathrm{light}}
=
8\times3
=
24
\label{eq:lighting_configurations}
\end{equation}
lighting configurations. These transformations change the illumination appearance of the observations while preserving the physical scene, instruction, and demonstrated actions.

\paragraph{Sensor Noise.}
As shown in Fig.~\ref{fig:supp_noise}, we apply eight types of image degradation. Each type has three severity levels, resulting in
\begin{equation}
N_{\mathrm{noise}}
=
8\times3
=
24
\label{eq:noise_configurations}
\end{equation}
noise configurations. These degradations are applied to the visual observations without changing the instruction or demonstrated actions, providing different observation qualities for the same physical execution.

\subsubsection{Language Perturbations.}
We construct instruction paraphrases in five categories: goal first, spatial rewriting, step breakdown, irrelevant additions, and commonsense addition. These categories vary the presentation of the task goal, spatial description, procedural structure, contextual information, and commonsense guidance while retaining the intended task objective. For each task, we generate four distinct paraphrases per category, yielding
\begin{equation}
N_{\mathrm{language}}
=
5\times4
=
20
\label{eq:language_configurations}
\end{equation}
instruction variants. The paraphrased instruction replaces the original instruction throughout the associated trajectory, while observations and demonstrated actions remain unchanged. Tab.~\ref{tab:supp_language} provides one example from each category for the original instruction ``Sort the LEGO blocks by color''.

\subsection{Progress-Preserving Trajectories.}
\label{sec:trajectory_annotation}

We construct progress-preserving trajectories through obstacle addition and initialization changes in both LIBERO and real world tasks. These perturbations modify physical configurations while retaining the original task goal. Demonstrations are collected under each modified configuration to capture the required action adjustments. Original and perturbed executions are associated through task stage annotations rather than synchronized frame indices.

\subsubsection{State Perturbations.}

\paragraph{Obstacle Addition.}
We introduce two obstacles into each task scene using two obstacle combinations and five predefined placement configurations. Each placement configuration specifies the positions of both obstacles. We collect five trajectories for each setting to capture action diversity, producing
\begin{equation}
N_{\mathrm{obstacle}}
=
2\times5\times5
=
50
\label{eq:obstacle_trajectories}
\end{equation}
obstacle perturbed trajectories per task in both LIBERO and the real world.

\paragraph{Initialization Changes.}
We define ten initial state configurations for each task in LIBERO and the real world. Five trajectories are collected under each configuration to capture diverse executions from the same initial state, resulting in
\begin{equation}
N_{\mathrm{initialization}}
=
10\times5
=
50
\label{eq:initialization_trajectories}
\end{equation}
initialization perturbed trajectories per task.

\subsubsection{Demonstration Collection.}
\label{sec:demonstration_collection}
For LIBERO, we use $\pi_0$ to generate new trajectories under the modified physical configurations. Task completion is determined using the LIBERO evaluation criteria, and only successful executions are retained. Real world demonstrations are collected through manual teleoperation and checked to ensure successful task completion. Each perturbed trajectory is associated with the original demonstration for stage correspondence, while retaining its own demonstrated actions for DBC supervision.

\begin{table*}[t]
\centering
\caption{Stage annotation for the LIBERO task ``put the bowl on the plate''. Simulator states provide explicit criteria for identifying operation stages, followed by manual inspection of ambiguous transitions.}
\label{tab:supp_libero_stages}
\footnotesize
\setlength{\tabcolsep}{5pt}
\renewcommand{\arraystretch}{1.15}
\begin{tabular}{@{}ccc@{}}
\toprule
\parbox[c]{0.13\textwidth}{Stage}
& \parbox[c]{0.29\textwidth}{\centering Description}
& \parbox[c]{0.52\textwidth}{\centering Annotation criterion} \\
\midrule
\parbox[c]{0.13\textwidth}{0. Initial}
& \parbox[c]{0.29\textwidth}{Initial observation and action preparation.}
& \parbox[c]{0.52\textwidth}{The robot has not yet entered the grasping region.} \\
\parbox[c]{0.13\textwidth}{1. Approach}
& \parbox[c]{0.29\textwidth}{The gripper approaches the target bowl.}
& \parbox[c]{0.52\textwidth}{The end effector enters a specified distance threshold around the bowl.} \\
\parbox[c]{0.13\textwidth}{2. Grasp}
& \parbox[c]{0.29\textwidth}{The robot grasps and lifts the bowl.}
& \parbox[c]{0.52\textwidth}{The gripper closes, and the bowl is securely grasped and lifted from the table.} \\
\parbox[c]{0.13\textwidth}{3. Transport}
& \parbox[c]{0.29\textwidth}{The robot moves the bowl above the plate.}
& \parbox[c]{0.52\textwidth}{The bowl enters the target region above the plate.} \\
\parbox[c]{0.13\textwidth}{4. Place}
& \parbox[c]{0.29\textwidth}{The robot places the bowl and releases the gripper.}
& \parbox[c]{0.52\textwidth}{The bowl contacts the plate, the gripper releases it, and the LIBERO success predicate is satisfied.} \\
\bottomrule
\end{tabular}
\end{table*}

\begin{table*}[t]
\centering
\caption{Stage annotation for the real world task ``stack block''. Annotators identify operation stages from recorded executions of the instruction ``Place the blue block on the red block.''}
\label{tab:supp_real_stages}
\footnotesize
\setlength{\tabcolsep}{5pt}
\renewcommand{\arraystretch}{1.15}
\begin{tabular}{@{}ccc@{}}
\toprule
\parbox[c]{0.13\textwidth}{Stage}
& \parbox[c]{0.29\textwidth}{\centering Description}
& \parbox[c]{0.52\textwidth}{\centering Annotation criterion} \\
\midrule
\parbox[c]{0.13\textwidth}{0. Initial}
& \parbox[c]{0.29\textwidth}{Initial observation and target identification.}
& \parbox[c]{0.52\textwidth}{The robot has not yet approached the blue block.} \\
\parbox[c]{0.13\textwidth}{1. Approach}
& \parbox[c]{0.29\textwidth}{The gripper approaches the blue block.}
& \parbox[c]{0.52\textwidth}{The gripper moves above the blue block and prepares to descend.} \\
\parbox[c]{0.13\textwidth}{2. Grasp}
& \parbox[c]{0.29\textwidth}{The robot grasps the blue block.}
& \parbox[c]{0.52\textwidth}{The gripper closes and securely lifts the blue block.} \\
\parbox[c]{0.13\textwidth}{3. Transport}
& \parbox[c]{0.29\textwidth}{The robot moves the blue block above the red block.}
& \parbox[c]{0.52\textwidth}{The center of the blue block enters the placement region above the red block.} \\
\parbox[c]{0.13\textwidth}{4. Place}
& \parbox[c]{0.29\textwidth}{The robot stacks and releases the blue block.}
& \parbox[c]{0.52\textwidth}{The blue block rests stably on the red block, and the gripper releases it.} \\
\parbox[c]{0.13\textwidth}{5. Complete}
& \parbox[c]{0.29\textwidth}{The robot withdraws after placement.}
& \parbox[c]{0.52\textwidth}{The robot moves away from the blocks while the stack remains stable.} \\
\bottomrule
\end{tabular}
\end{table*}

\subsubsection{Stage Annotation.}
\label{sec:stage_annotation}

We define a set of explicitly named operation stages for each task and use the same stage definitions for both its original and perturbed demonstrations. These definitions describe the semantic progression toward completion of the task goal rather than intervals of a fixed temporal length, allowing corresponding stages to occur at different frame indices and extend over different durations.

\paragraph{LIBERO annotation.}
For each task, we identify operation stages by applying explicit rules that take into account end effector poses, gripper states, object poses, contact information, and task success predicates. The resulting annotations are subject to manual inspection to identify ambiguous frames around transitions between stages and exclude them from stage supervision. The intervals excluded through this procedure are brief and do not have a substantial effect on the stage segmentation. Tab.~\ref{tab:supp_libero_stages} presents an example of the annotation rules for ``put the bowl on the plate.''

\paragraph{Real world annotation.}
Annotators manually divide each real world trajectory into clearly defined operation stages according to the observable progress of task execution, identifying the key task frames and the boundaries between stages. Frames that remain ambiguous between adjacent stages are excluded from stage supervision according to the same procedure used for LIBERO. Tab.~\ref{tab:supp_real_stages} presents an annotation example for the stack block task with the instruction ``Place the blue block on the red block.''

\paragraph{Stage correspondence.}
For PPC, a selected window taken from the original demonstration serves as the anchor. Windows drawn from its associated perturbed trajectories serve as positive examples when they belong to the same stage as the anchor and as negative examples when they belong to different stages. Participation in PPC is restricted to windows with unambiguous stage labels. These same labels are also used to supervise event classification, providing consistent supervision of operation stages across executions that involve different movements and extend over different durations.

\subsection{Dataset Statistics}
\label{sec:dataset_statistics}

Each task in LIBERO and our real world dataset contains 50 original demonstrations. For action-preserving trajectories, every original demonstration is expanded using all configurations of background changes, viewpoint shifts, lighting changes, sensor noise, and language perturbations. Visual variants are recorded by replaying the original action sequence under modified observation conditions. Language variants associate the recorded execution with a paraphrased instruction. These variants retain the demonstrated actions without requiring new action trajectories.

For progress-preserving trajectories, a single state perturbed trajectory can establish stage correspondence with multiple original demonstrations. We manually verify that the configurations used for initialization changes are absent from the original demonstrations. We therefore collect 50 trajectories per state perturbation category for each task, rather than collecting 50 trajectories for every original demonstration. Both obstacle addition and initialization changes contain 50 trajectories per task rather than $50\times50$.

Tab.~\ref{tab:supp_dataset_statistics} summarizes the demonstration counts. LIBERO contains four suites with ten tasks each, while the real world dataset contains four tasks.

\begin{table*}[t]
\centering
\caption{Demonstration counts by perturbation category. Action-preserving variants are generated for every original demonstration, while each state perturbation category contains 50 newly collected trajectories per task.}
\label{tab:supp_dataset_statistics}
\footnotesize
\setlength{\tabcolsep}{5pt}
\renewcommand{\arraystretch}{1.15}
\begin{tabular}{@{}lcccc@{}}
\toprule
Demonstration category
& Per task
& \begin{tabular}[c]{@{}c@{}}Per LIBERO suite\\(10 tasks)\end{tabular}
& \begin{tabular}[c]{@{}c@{}}LIBERO total\\(40 tasks)\end{tabular}
& \begin{tabular}[c]{@{}c@{}}Real world total\\(4 tasks)\end{tabular} \\
\midrule
Original demonstrations
& $50$
& $50\times10$
& $50\times40$
& $50\times4$ \\
\midrule
\multicolumn{5}{@{}l}{\textit{Action-preserving trajectories}} \\
Background Changes
& $20\times50$
& $20\times50\times10$
& $20\times50\times40$
& $20\times50\times4$ \\
Viewpoint Shifts
& $27\times50$
& $27\times50\times10$
& $27\times50\times40$
& $27\times50\times4$ \\
Lighting Changes
& $24\times50$
& $24\times50\times10$
& $24\times50\times40$
& $24\times50\times4$ \\
Sensor Noise
& $24\times50$
& $24\times50\times10$
& $24\times50\times40$
& $24\times50\times4$ \\
Language Perturbations
& $20\times50$
& $20\times50\times10$
& $20\times50\times40$
& $20\times50\times4$ \\
\midrule
\multicolumn{5}{@{}l}{\textit{Progress-preserving trajectories}} \\
Obstacle Addition
& $50$
& $50\times10$
& $50\times40$
& $50\times4$ \\
Initialization Changes
& $50$
& $50\times10$
& $50\times40$
& $50\times4$ \\
\midrule
All perturbed demonstrations
& 5,850
& 58,500
& 234,000
& 23,400 \\
Total including original demonstrations
& 5,900
& 59,000
& 236,000
& 23,600 \\
\bottomrule
\end{tabular}
\end{table*}

%% file: supplement/1_implementation.tex
\section{Implementation Details}
\label{sec:supp_implementation}

\subsection{Model Architecture}
\label{sec:supp_architecture}

AlignVLA uses SigLIP and DINOv2 as its visual backbone, with each encoder producing 256 tokens per image in 1152 and 1024 dimensions, respectively. Their concatenated features are mapped into the 4096-dimensional LLaMA2 hidden space through a three-layer fused multimodal MLP. The current robot state $\mathbf{s}_t$ is projected into a 4096-dimensional token by a linear state projector. This token is appended to the visual and language token sequence for each observation frame, allowing the backbone to integrate the current physical state with the observation history and task instruction. Tab.~\ref{tab:supp_architecture} summarizes the module specifications and tensor dimensions.

The Progress Projector is a two-layer MLP that maps the contextual features into 768-dimensional progress tokens. Its output $\mathbf{Z}_t$ is supplied directly to the cross attention layers of the DiT action expert as keys and values. The DiT uses a 768-dimensional hidden space and twelve transformer blocks, each containing self attention, cross attention, and a two-layer MLP with GELU activation. Noisy actions are embedded through a linear layer, while diffusion timestep encodings are processed by a two-layer embedder. The final layer produces noise predictions for the action positions.

Stage embeddings are derived from the same progress tokens used for action conditioning. Task specific linear classifiers map the resulting 768-dimensional embeddings to stage probabilities. These classifiers provide auxiliary supervision during training, while the Progress Projector remains part of the action generation path during inference.

\begin{table*}[t]
\centering
\caption{Detailed architecture of AlignVLA. Module specifications and tensor dimensions summarize the complete framework, including visual, language, and robot state processing, action generation, and stage supervision.}
\label{tab:supp_architecture}
\footnotesize
\setlength{\tabcolsep}{4pt}
\renewcommand{\arraystretch}{1.15}

\def\ArchSubWidth{3.1cm}
\def\ArchLayerWidth{1.6cm}
\def\ArchInputWidth{4.3cm}
\def\ArchOutputWidth{3.7cm}


\resizebox{\textwidth}{!}{%
\begin{tabular}{@{}cc@{}}
\toprule
Module
&
\begin{tabular}[c]{@{}cccc@{}}
\makebox[\ArchSubWidth][c]{Submodule}
& \makebox[\ArchLayerWidth][c]{Layer Num.}
& \makebox[\ArchInputWidth][c]{Input Shape}
& \makebox[\ArchOutputWidth][c]{Output Shape}
\end{tabular}
\\
\midrule
Vision Encoder (730.912M)
&
\begin{tabular}[c]{@{}cccc@{}}
\makebox[\ArchSubWidth][c]{SigLIP}
& \makebox[\ArchLayerWidth][c]{27}
& \makebox[\ArchInputWidth][c]{$(B\cdot L,V,3,H_{\mathrm{img}},W_{\mathrm{img}})$}
& \makebox[\ArchOutputWidth][c]{$(B\cdot L,256V,1152)$}
\\
\makebox[\ArchSubWidth][c]{DINOv2}
& \makebox[\ArchLayerWidth][c]{24}
& \makebox[\ArchInputWidth][c]{$(B\cdot L,V,3,H_{\mathrm{img}},W_{\mathrm{img}})$}
& \makebox[\ArchOutputWidth][c]{$(B\cdot L,256V,1024)$}
\end{tabular}
\\
\midrule
MM Projector (71.386M)
&
\begin{tabular}[c]{@{}cccc@{}}
\makebox[\ArchSubWidth][c]{Fused MLP}
& \makebox[\ArchLayerWidth][c]{3}
& \makebox[\ArchInputWidth][c]{$(B\cdot L,256V,2176)$}
& \makebox[\ArchOutputWidth][c]{$(B\cdot L,256V,4096)$}
\end{tabular}
\\
\midrule
State Projector (0.033M)
&
\begin{tabular}[c]{@{}cccc@{}}
\makebox[\ArchSubWidth][c]{Linear}
& \makebox[\ArchLayerWidth][c]{1}
& \makebox[\ArchInputWidth][c]{$(B,d_s)$}
& \makebox[\ArchOutputWidth][c]{$(B,1,4096)$}
\end{tabular}
\\
\midrule
LLM Backbone (6738.940M)
&
\begin{tabular}[c]{@{}cccc@{}}
\makebox[\ArchSubWidth][c]{LLaMA2}
& \makebox[\ArchLayerWidth][c]{32}
& \makebox[\ArchInputWidth][c]{$(B\cdot L,256V+T+1,4096)$}
& \makebox[\ArchOutputWidth][c]{$(B,L,4096)$}
\end{tabular}
\\
\midrule
Progress Projector (2.492M)
&
\begin{tabular}[c]{@{}cccc@{}}
\makebox[\ArchSubWidth][c]{Projection MLP}
& \makebox[\ArchLayerWidth][c]{2}
& \makebox[\ArchInputWidth][c]{$(B,L,4096)$}
& \makebox[\ArchOutputWidth][c]{$(B,L,768)$}
\end{tabular}
\\
\midrule
Stage Classifiers (0.062M)
&
\begin{tabular}[c]{@{}cccc@{}}
\makebox[\ArchSubWidth][c]{Task-specific Classifier}
& \makebox[\ArchLayerWidth][c]{1 per task}
& \makebox[\ArchInputWidth][c]{$(N_{\mathrm{task}},768)$}
& \makebox[\ArchOutputWidth][c]{$(N_{\mathrm{task}},C_{\mathrm{task}})$}
\end{tabular}
\\
\midrule
DiT (135M)
&
\begin{tabular}[c]{@{}cccc@{}}
\makebox[\ArchSubWidth][c]{Action Embedder}
& \makebox[\ArchLayerWidth][c]{1}
& \makebox[\ArchInputWidth][c]{$(B,H,d_a)$}
& \makebox[\ArchOutputWidth][c]{$(B,H,768)$}
\\
\makebox[\ArchSubWidth][c]{Timestep Embedder}
& \makebox[\ArchLayerWidth][c]{2}
& \makebox[\ArchInputWidth][c]{$(B,256)$}
& \makebox[\ArchOutputWidth][c]{$(B,1,768)$}
\\
\makebox[\ArchSubWidth][c]{Self-Attention + MLP}
& \makebox[\ArchLayerWidth][c]{12}
& \makebox[\ArchInputWidth][c]{$(B,H+1,768)$}
& \makebox[\ArchOutputWidth][c]{$(B,H+1,768)$}
\\
\makebox[\ArchSubWidth][c]{Cross-Attention}
& \makebox[\ArchLayerWidth][c]{12}
& \makebox[\ArchInputWidth][c]{%
\begin{tabular}[c]{@{}c@{}}
$(B,H+1,768)$\\
$+(B,L,768)$
\end{tabular}}
& \makebox[\ArchOutputWidth][c]{$(B,H+1,768)$}
\\
\makebox[\ArchSubWidth][c]{Final Layer}
& \makebox[\ArchLayerWidth][c]{1}
& \makebox[\ArchInputWidth][c]{$(B,H+1,768)$}
& \makebox[\ArchOutputWidth][c]{$(B,H,d_a)$}
\end{tabular}
\\
\bottomrule
\end{tabular}%
}
\end{table*}

Here, $B$ denotes the batch size, $V$ the number of camera views, and $T$ the number of language tokens. $L$ denotes the observation history length, $H$ the action prediction horizon, $d_a$ the action dimension, and $d_s$ the dimension of the robot state vector. We use $L=4$, $H=8$, $d_a=7$, and $H_{\mathrm{img}}=W_{\mathrm{img}}=224$. The projected current state token is shared across the $L$ frame sequences, accounting for the additional token in the backbone input. The additional action sequence token represents the diffusion timestep. For stage classification, $N_{\mathrm{task}}$ denotes the number of selected valid windows associated with a particular task, and $C_{\mathrm{task}}$ denotes the number of stages defined for that task.

\subsection{Progress Chunking}
\label{sec:supp_progress_chunking}

Progress chunking uses annotated operation stages to organize the training windows for PPC. The representation $\mathbf{Z}_t$ provides progress tokens for action generation, while stage labels establish correspondence between windows from different executions. Annotation details are provided in Sec.~\ref{sec:stage_annotation}.

\noindent\textbf{Window grouping.}
Windows are grouped according to their annotated stages rather than their temporal positions. For example, grasping may occupy frames 20--34 in an original demonstration and frames 31--52 in an associated perturbed execution. These intervals supply corresponding stage examples despite their different boundaries and durations. Windows with ambiguous stage labels are excluded from PPC sampling.

\noindent\textbf{Supervision construction.}
For each selected original anchor, candidate windows are drawn from its associated state perturbed trajectories. Stage labels determine membership in $\mathcal{P}^{+}(i)$ and $\mathcal{P}^{-}(i)$ within the candidate set $\mathcal{C}(i)$. Anchors lacking either positive or negative candidates are excluded from $\mathcal{I}_o$. Event classification uses the original anchors and perturbed candidates in $\mathcal{B}_P$, with each window counted once. Both objectives use the same stage annotations, which are supplied only as training targets.

\noindent\textbf{Inference.}
The visual observations, task instruction, and current robot state are processed through the backbone and Progress Projector to produce conditioning tokens for the DiT action expert. The robot executes a selected prefix of the predicted action chunk before updating its observations and state for the next prediction. Auxiliary branches for stage contrastive learning and event classification are removed, while the state projector and Progress Projector remain in the action generation path. Inference requires neither paired demonstrations nor stage labels or window grouping.

%% file: supplement/2_evaluation.tex
\makeatletter
\setlength{\@dblfptop}{0pt}
\makeatother

\section{Real World Evaluation Details}
\label{sec:supp_real_protocol}

We select three long horizon tasks and one short horizon task to assess model performance in real world manipulation. Task success rate is used as the evaluation metric throughout. Each rollout receives a binary score of 1 for successful completion and 0 otherwise. To maintain a consistent criterion across tasks, partial completion of a long horizon task receives no fractional credit and is scored as 0.

\begin{figure*}[p]
\centering
\includegraphics[width=\textwidth]{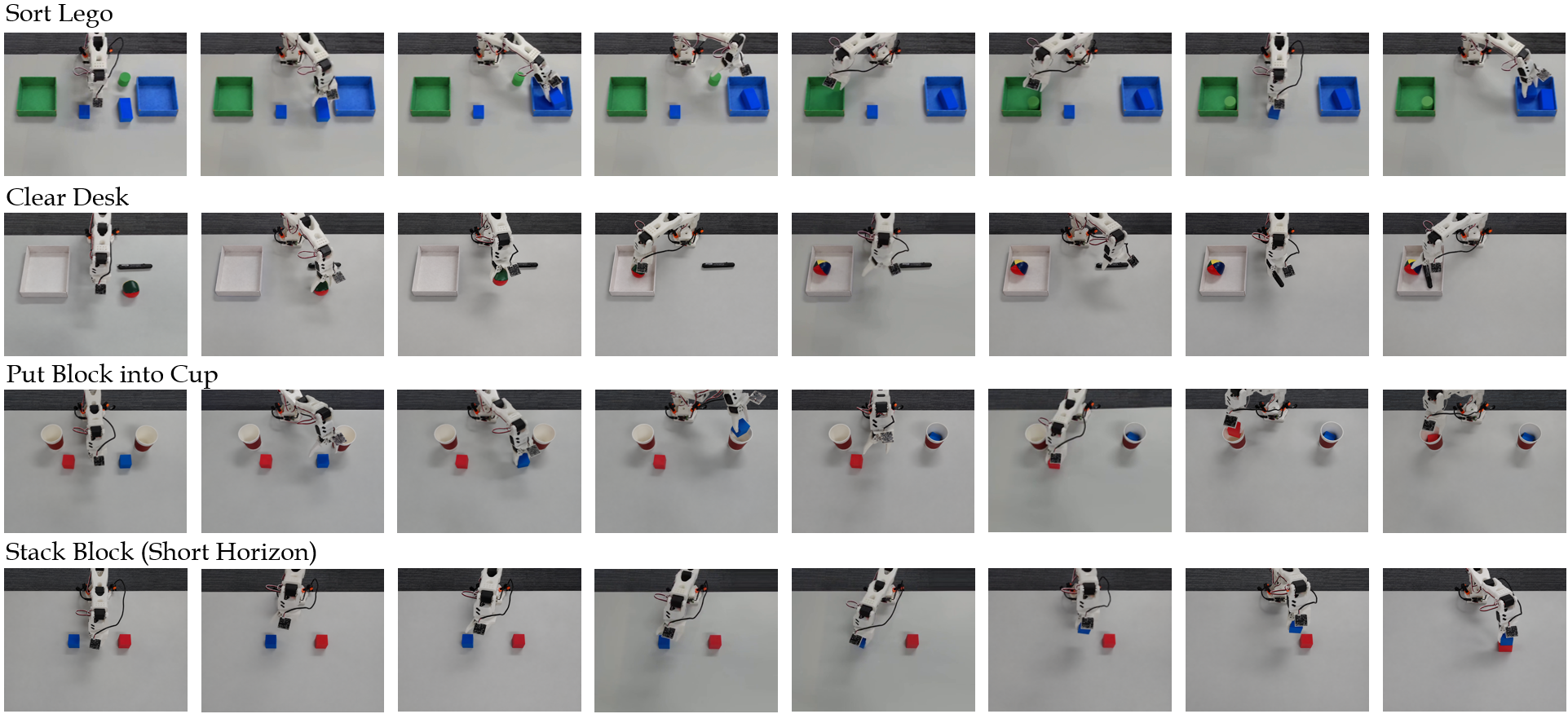}
\caption{Representative execution sequences of the four real world tasks. Sort LEGO, clear desk, and put block into cup are long horizon tasks, while stack block is a short horizon task.}
\label{fig:supp_task_demo}
\end{figure*}

Under standard conditions, we perform 50 rollouts per task. Under perturbed conditions, we evaluate each task using the perturbation configurations specified for that task in the dataset. One rollout is performed for each specific perturbation configuration. Success rates are calculated as the proportion of successful rollouts among the evaluated configurations. Fig.~\ref{fig:supp_task_demo} presents representative video frames from the four tasks, with stack block serving as the short horizon task.

